\documentclass[conference]{IEEEtran}
\IEEEoverridecommandlockouts
\usepackage[T1]{fontenc}
\usepackage{newtxtext,newtxmath} 
\usepackage{cite}
\usepackage{amsmath}
\usepackage{graphicx}
\usepackage{booktabs}
\usepackage{multirow}
\usepackage{xcolor}
\usepackage[hidelinks]{hyperref}
\usepackage{tikz}
\usetikzlibrary{arrows.meta,positioning}

\begin{document}

\title{Minute-Scale Forecasting of AI Data-Center Power and Cooling Load Using GPU-Level Telemetry}

\author{\IEEEauthorblockN{
\text {Kristian Dalland}\IEEEauthorrefmark{1}, 
\text{Hannan Chen}\IEEEauthorrefmark{2},  
\text{Kyongmin Yeo}\IEEEauthorrefmark{3}, 
\text{Jiri Navratil}\IEEEauthorrefmark{3}, 
\\ 
\text{Souma Chowdhury}\IEEEauthorrefmark{1}, 
\text{Jie Zhang}\IEEEauthorrefmark{2}, \textit 
\text{Ehsan Esfahani}\IEEEauthorrefmark{1}
}
\IEEEauthorblockA{\IEEEauthorrefmark{1} University at Buffalo, Buffalo, NY, USA \\
\IEEEauthorrefmark{2}The University of Texas at Dallas, Richardson, TX, USA \\
\IEEEauthorrefmark{3} IBM
}
Email: ehsanesf@buffalo.edu
}

\maketitle

\begin{abstract}

Accurate minute-scale forecasting of AI data-center power demand is important for cooling-system operation and grid coordination. Using GPU-level telemetry from the MIT Supercloud dataset, we show that 88\% of the squared five-minute changes in aggregate GPU power arise from fluctuations within running jobs, motivating a bottom-up forecasting approach. We propose a bottom-up predictor–corrector (BUPC) framework that combines a quantile PatchTST with an adaptive cross-channel corrector to forecast individual GPU power trajectories and aggregate demand. Using 30 days of telemetry and six held-out test days, BUPC achieves mean absolute errors of 1.3\% and 2.1\% of average GPU load at 5- and 30-minute horizons, respectively. Compared with a Long Short-Term Memory (LSTM) baseline, BUPC reduces mean absolute scaled error (MASE) by 9.5\% and 3.9\% at these horizons and improves upon a zero-shot foundation model by 5.5\% at 30 minutes. The forecasts are also evaluated using a simulated cooling plant, where improvements in GPU-load forecasting do not consistently translate into better cooling-power predictions. Adaptive conformal prediction intervals achieve approximately 90\% aggregate coverage, although reliability deteriorates during synchronized GPU-power drops. These results demonstrate the potential and limitations of GPU-level probabilistic forecasting for data-center power management.
\end{abstract}


\section{Introduction}

The rapid growth of artificial intelligence (AI) workloads is increasing both the magnitude and variability of data-center electricity demand~\cite{iea2025energyai}. GPU-intensive computing clusters exhibit rapid power fluctuations associated with changes in computational activity, utilization, and job scheduling. These variations create challenges for power management, cooling-system operation, and coordination with the electric grid. Accurate minute-scale forecasting of GPU power and cooling demand can support proactive resource allocation, plant scheduling, and grid-interactive data-center operation~\cite{chen2025aigrid}.

Recent studies have investigated data-driven approaches for forecasting data-center electricity demand, primarily using aggregate load measurements. Other studies have examined the power consumption and management of individual computational jobs~\cite{antici2023pm100}. More directly related to this work, Mughees et al.~\cite{mughees2025stlf} evaluated LSTM, gated recurrent unit (GRU), and convolutional neural network (CNN) models for forecasting aggregate GPU power using the MIT Supercloud dataset at a 90-second horizon. Wang et al.~\cite{wang2026seq2point} proposed a sequence-to-point knowledge-distillation framework for GPU-node power forecasting using the same dataset, emphasizing computational efficiency. However, the use of multichannel GPU telemetry for longer-horizon bottom-up load forecasting, aggregate uncertainty quantification, and downstream cooling-power prediction remains less explored.

Forecasting individual GPUs before aggregation provides an opportunity to capture relationships among power consumption, computational utilization, memory activity, and thermal conditions. However, the effectiveness of this approach depends on the predictability of individual workloads, changes in the population of active jobs, and dependence among GPU forecasting errors. These factors motivate evaluating bottom-up forecasting against direct aggregate forecasting while accounting for uncertainty at both GPU and system levels.

In this paper, we propose a bottom-up predictor--corrector (BUPC) framework that combines quantile PatchTST~\cite{nie2023patchtst} with an adaptive cross-channel correction network to forecast GPU power over 5- and 30-minute horizons. The contributions are threefold:
(i) a GPU-level forecasting framework that integrates multichannel telemetry, online correction, and bottom-up aggregation;
(ii) an empirical evaluation of bottom-up versus aggregate forecasting, including characterization of within-job variability and major sources of prediction error; and
(iii) an assessment of aggregate forecast uncertainty and the propagation of GPU-load prediction errors to simulated cooling-plant power demand.

\section{Problem Formulation and Data Description}
\label{sec:data}

\subsection{Problem Formulation}

Let $\mathcal{G}(t)$ denote the set of GPUs running jobs at time $t$, and let $p_i(t)$ represent the power consumption of GPU $i$. The aggregate GPU power is
$T(t)=\sum_{i\in\mathcal{G}(t)}p_i(t)$,
which represents the GPU component of IT demand rather than total facility power.

For each GPU, the multivariate telemetry vector
$\mathbf{x}_i(t)\in\mathbb{R}^{C}$ includes power, utilization, memory activity, and temperature. Given a lookback window of $L$ samples, the objective is to forecast its power trajectory over $H$ future steps:
\begin{equation}
\hat{\mathbf p}_i(t+1:t+H)
=f_\theta\big(\mathbf{x}_i(t-L+1:t)\big).
\label{eq:gpu_forecast}
\end{equation}
The forecasts of GPUs active at time $t$ are aggregated to estimate future GPU power, which is subsequently used to predict cooling-plant electricity demand. The active GPU set is fixed at the forecast origin; future job arrivals and departures are not explicitly predicted.

\subsection{MIT Supercloud Dataset}

We use the MIT Supercloud dataset~\cite{samsi2021supercloud}, containing GPU-level telemetry from the TX-GAIA system equipped with NVIDIA V100 GPUs. The selected 30-day period (Aug. 17--Sept. 15, 2021) includes 25,099 job files. Six telemetry channels are available per GPU: power consumption, GPU and memory utilization, memory usage, and two temperature measurements. Timestamps are converted to UTC, and measurements are resampled at 10-s intervals.

During this period, aggregate GPU power averages 28.5\,kW, with approximately 365 GPUs running jobs at a given time. A 40-h system stall is excluded from the analysis.

\subsection{Cooling-System Simulation}

We use the ``Alpha Data Center Cooling'' framework~\cite{wu2025alpha} to simulate a cooling plant comprising chillers, pumps, and cooling towers. 
Measured GPU power is scaled by a factor of 100 to represent the IT load of a hypothetical larger facility, rather than the actual cooling demand of MIT Supercloud. The simulation uses a fixed two-chiller schedule and ERA5 wet-bulb temperature data~\cite{hersbach2020era5}, producing an average cooling-plant power demand of approximately 620\,kW.

A continuous 30-day simulation is performed after a two-hour initialization period, with plant states recorded every five minutes. The simulated cooling-power trajectory serves as the reference for evaluating downstream cooling forecasts.

\section{Proposed Forecasting Framework}\label{sec:method}

\begin{figure}[!t]
\centering
\includegraphics[width=\columnwidth]{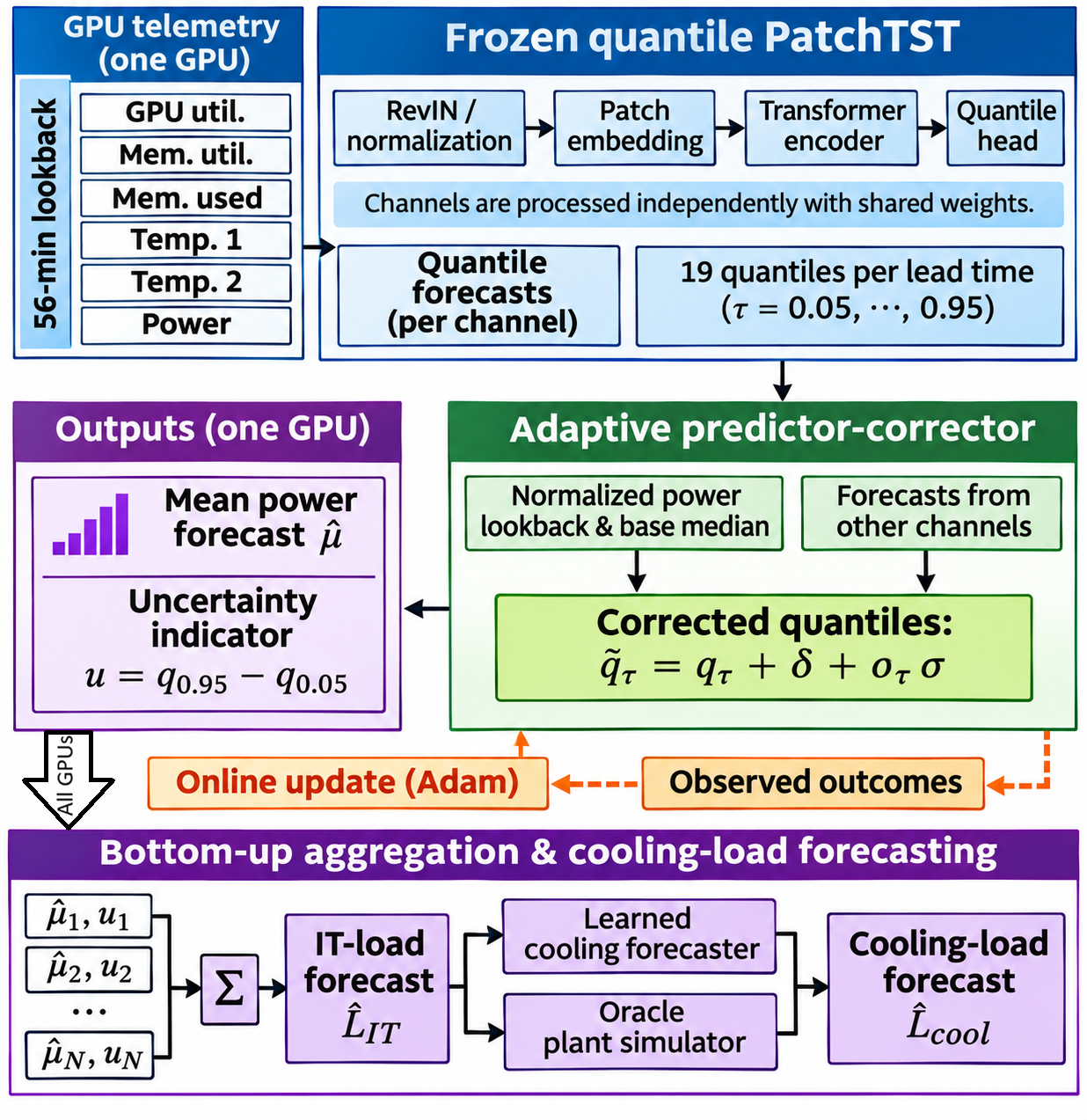}
\vspace{-10pt}
\caption{BUPC architecture: a quantile PatchTST with an adaptive cross-channel predictor--corrector for GPU-level power and uncertainty forecasting, followed by bottom-up aggregation and cooling-load prediction.}
\label{fig:pc}
\end{figure}

The proposed bottom-up predictor--corrector (BUPC) framework forecasts individual GPU power and aggregates them to estimate system-level GPU demand (Fig.~\ref{fig:pc}). At each forecast origin $t$, the preceding 56\,min of six-channel telemetry are used to predict the power of GPUs in $\mathcal{G}(t)$ over 5- and 30-min horizons (30 and 180 steps at 10-s resolution). Future job arrivals and departures are not explicitly predicted. A quantile PatchTST provides initial forecasts, while an adaptive cross-channel corrector refines the predicted power quantiles.

\subsection{Quantile PatchTST Predictor}

The base predictor is a channel-independent PatchTST~\cite{nie2023patchtst}. Each telemetry channel is normalized and divided into overlapping 16-sample patches with stride 8. Three Transformer encoder layers extract temporal features, sharing parameters across channels. The predictor outputs 19 quantiles, $\tau\in\{0.05,0.10,\ldots,0.95\}$, per channel and future step.

The predictor is trained offline using pinball loss, weighted across channels by their mean absolute one-step changes and across lead times by $1/\sqrt{k}$. Its parameters are subsequently frozen. We denote the power-channel quantiles by $q_{i,\tau}(t+k)$; the remaining channel forecasts provide inputs to the corrector.

\subsection{Cross-Channel Predictor--Corrector and Online Adaptation}

A lightweight corrector combines the window-normalized power lookback and predicted power median with forecasts of the remaining telemetry channels. Its temporal and cross-channel contributions form an additive correction:
\begin{equation}
\delta_i(t+k)=\delta_i^{\mathrm{temp}}(t+k)+\delta_i^{\mathrm{cross}}(t+k).
\label{eq:correction}
\end{equation}
The corrected power quantiles are
\begin{equation}
\tilde q_{i,\tau}(t+k)=q_{i,\tau}(t+k)+\delta_i(t+k)+o_{\tau}\sigma_i(t),
\label{eq:corrected_quantiles}
\end{equation}
where $\sigma_i(t)$ is the standard deviation of the observed power window and $o_{\tau}$ is a learned quantile-specific offset. The correction is initialized to zero and trained offline using pinball loss.
During inference, PatchTST remains frozen while the corrector is updated using observations whose prediction horizons have been completed. The corrector is optimized using Adam, with online configurations selected on validation data and detailed in Section~\ref{sec:exp}.

\subsection{Aggregate GPU-Power and Cooling-Demand Forecasting}

A point estimate for each GPU is obtained by trapezoidal integration of its corrected quantiles. The aggregate power forecast sums these quantile-derived approximate means, rather than medians, because expectations are additive~\cite{bentaieb2021hierarchical}:
\begin{equation}
\hat T(t+k)=\sum_{i\in\mathcal{G}(t)}\hat\mu_i(t+k),
\label{eq:bottom_up_aggregate}
\end{equation}
where $\hat\mu_i(t+k)$ approximates mean GPU power. Summing medians instead increased aggregate MSE by 8--18\% in our experiments.
The predicted quantiles also provide a GPU-level uncertainty indicator:
\begin{equation}
u_i(t+k)=\tilde q_{i,0.95}(t+k)-\tilde q_{i,0.05}(t+k).
\label{eq:gpu_uncertainty_indicator}
\end{equation}
To examine uncertainty aggregation under different error-dependence assumptions, we consider
\begin{equation}
U_{\mathrm{ind}}(t+k)=\sqrt{\sum_{i\in\mathcal{G}(t)}u_i^2(t+k)},\quad
U_{\mathrm{dep}}(t+k)=\sum_{i\in\mathcal{G}(t)}u_i(t+k).
\label{eq:aggregate_uncertainty_indicators}
\end{equation}
These represent independence-style and fully positively dependent scaling scenarios, respectively, rather than guaranteed prediction intervals. Aggregate uncertainty is subsequently calibrated using delayed forecast errors.

The aggregate GPU-power forecasts drive two cooling-power prediction approaches: a gradient-boosted-tree model using historical plant power, GPU load, and wet-bulb temperature; and an oracle plant model initialized from the recorded simulator state. The latter isolates the influence of GPU-load forecasting errors on simulated cooling demand.

\section{Experimental Setup}\label{sec:exp}

\subsection{Data Preparation and Evaluation Protocol}

The 30-day dataset is partitioned by whole days, with six days reserved for testing and three for validation. Each 56-min input window and its prediction horizon remain within a single day. The GPU predictor is trained on 507 long-job recordings, excluding 25 associated with test days, with no job overlap between training and testing. PC-Total is trained on 18 days of aggregate telemetry.

Forecasts are issued every 5\,min and evaluated across all lead times at 10-s resolution. The test set contains 1,656 and 1,626 forecasts at 5- and 30-min horizons, respectively, each involving approximately 345 active GPUs. BUPC uses online correction at both horizons, while PC-Total uses online adaptation at 5\,min and offline correction at 30\,min, as selected by validation MSE. The validation-selected online configurations use learning rates of $10^{-4}$ and $3\times10^{-4}$, with 3 and 1 Adam steps and 8- and 12-h history buffers, at 5- and 30-min horizons, respectively.


\subsection{Benchmark Models}

Two baselines forecast individual GPUs before aggregation: a two-layer LSTM with 128 hidden units and the zero-shot PatchTST-FM~\cite{wen2026patchtstfm}. The LSTM was tested with both MSE and pinball losses; MSE yielded better forecast accuracy and was selected for comparison. To evaluate forecasting granularity, PC-Total applies the predictor--corrector directly to aggregate GPU power and five aggregated telemetry channels, while Zero-shot-Total applies the foundation model to aggregate power. Repeat-last holds the latest power observation constant over the horizon for another comparison.

Learned models are evaluated with three random seeds, and errors are averaged across seeds. A point-version LSTM corrector was also tested; BUPC achieved 5.5\% lower 5-min MASE without requiring additional model training.

\subsection{Performance Metrics and Statistical Analysis}
Forecast accuracy is assessed using mean absolute error (MAE), mean squared error (MSE), and mean absolute scaled error (MASE)~\cite{hyndman2006mase}, averaged over test forecasts and lead times. MASE normalizes MAE by the training-set mean absolute one-step change (0.29\,kW per 10\,s for GPU power and 2.05\,kW per 5\,min for cooling power). MAE and MSE are reported in kW and kW$^2$, respectively.

Methods are compared using relative error reductions and Diebold--Mariano tests~\cite{diebold1995comparing} with Newey--West variance estimates and Holm adjustment for multiple comparisons. We also assess performance across individual test days. Because forecasts are temporally dependent and cover only six held-out days, statistical conclusions are conditional on these test periods rather than evidence of generalization across independent operating conditions.

\section{Results and Discussion}\label{sec:results}

\subsection{Characterization of GPU Power Variability}
The change in aggregate GPU power can be decomposed into contributions from GPUs running at both endpoints and net power from GPUs starting or stopping. Within-job fluctuations account for 88\% of the squared 5-min load change; by 30\,min, starts and stops contribute approximately 40\%. This distinction motivates bottom-up forecasting of running GPUs while identifying job arrivals and departures as a growing source of uncertainty at longer horizons.

\subsection{IT-Load Forecasting Performance}
\begin{table}[b]
\centering

\caption{Aggregate GPU-power forecasting errors at 5- and 30-min horizons on test days. Lower is better; best values in bold.}

\label{tab:it}
\footnotesize
\setlength{\tabcolsep}{6pt}
\begin{tabular}{lcccccc}
\toprule
& \multicolumn{3}{c}{5\,min ahead} & \multicolumn{3}{c}{30\,min ahead} \\
\cmidrule(lr){2-4}\cmidrule(lr){5-7}
Method & MAE & MSE & MASE & MAE & MSE & MASE \\
\midrule
BUPC & 0.347 & 0.446 & 1.192 & \textbf{0.560} & \textbf{0.897} & \textbf{1.925} \\
LSTM & 0.383 & 0.471 & 1.317 & 0.582 & 0.912 & 2.002 \\
Zero-shot & \textbf{0.344} & 0.447 & \textbf{1.181} & 0.593 & 0.961 & 2.038 \\
PC-Total & 0.368 & 0.448 & 1.264 & 0.569 & 0.911 & 1.957 \\
Zero-shot-Total & 0.367 & \textbf{0.433} & 1.262 & 0.651 & 1.118 & 2.238 \\
Repeat-last & 0.395 & 0.517 & 1.359 & 0.599 & 1.013 & 2.060 \\
\bottomrule
\end{tabular}
\end{table}

Table~\ref{tab:it} summarizes GPU-load forecasting performance. BUPC achieves MAEs of 0.347 and 0.560\,kW at 5 and 30\,min, corresponding to 1.3\% and 2.1\% of mean GPU load. Relative to LSTM, BUPC reduces MASE by 9.5\% and 3.9\%, respectively (Holm-adjusted $p<0.001$ at both horizons), outperforming LSTM on all six test days. Its 5-min MSE is also 5.3\% lower ($p=0.017$). At 5\,min, zero-shot achieves marginally lower MASE than BUPC (1.181 versus 1.192), although the difference is not significant. At 30\,min, BUPC outperforms zero-shot, reducing MASE by 5.5\% ($p<0.001$) and MSE by 6.6\% ($p=0.017$). These results indicate a clearer advantage for BUPC at the longer horizon.


Forecasting individual GPUs rather than aggregate power improves zero-shot MASE by 6.4\% at 5\,min ($p=0.003$) and 8.9\% at 30\,min ($p<0.001$). Compared with PC-Total, BUPC reduces 5-min MASE by 5.7\% ($p=0.008$), while its 30-min improvement of 1.6\% is not significant. Thus, bottom-up forecasting benefits certain models and horizons but is not uniformly superior to direct aggregate forecasting.

\subsection{Predictor--Corrector Performance Analysis}
The adaptive corrector provides modest improvements in point accuracy: relative to frozen quantile PatchTST, MASE decreases from 1.199 to 1.192 at 5\,min and from 1.930 to 1.925 at 30\,min (both below 1\%). Its greater benefit is in probabilistic forecasting, reducing mean pinball loss across 19 quantiles by 4.7\% at 5\,min (95\% interval: 4.2--5.3\%) and 1.5\% at 30\,min (1.1--1.9\%). Empirical coverage of nominal 90\% per-GPU quantile intervals improves from 79\% to 83\% at 5\,min but remains below nominal coverage (78\% at 30\,min).

On an NVIDIA RTX 3050 laptop GPU, forecasting 342 active GPUs requires 0.15\,s and 0.18\,s for PatchTST at 5- and 30-min horizons, respectively, with an additional 0.001--0.002\,s for correction. Sequential online updates take another 1.4--1.8\,s, remaining well within the 5-min forecast interval. Thus, the corrector improves quantile forecasting with limited computational overhead, although its contribution to point accuracy is small.

\subsection{Sources of Large Forecast Errors}
Short, synchronized power drops across running GPUs account for disproportionate forecasting errors. Outside the excluded stall, aggregate GPU power drops by at least 4\,kW within approximately one minute on 23 occasions (seven on test days), recovering about four minutes later with little change in the number of active GPUs. These events involve approximately 79 GPUs across 66 jobs. Their timing suggests possible shared infrastructure activity, including monitoring and Lustre file-system traffic, although available logs cannot establish the cause. Despite overlapping only 0.9\% of 5-min test forecasts, these events account for 39\% of BUPC's squared error; at 30\,min, 2.8\% of forecasts account for 32\%.

At 30\,min, job arrivals and departures represent another important source of error. Retrospectively correcting BUPC forecasts using the realized net power from job starts and stops reduces MSE by approximately 35\%, demonstrating the potential value of workload information. This is an oracle diagnostic rather than a deployable forecasting method, as gradient-boosted trees using available scheduler and queue features could not reliably predict the net power change.

\subsection{Cooling-Power Forecasting Performance}

Using the oracle plant simulator (Table~\ref{tab:cool}), BUPC reduces cooling MASE relative to LSTM by 15.5\% at 5\,min ($p<0.001$) and relative to zero-shot by 7.4\% at 30\,min ($p=0.007$). However, PC-Total achieves the lowest 30-min cooling MASE (0.975 versus 0.981 for BUPC), and none of the cooling MSE differences between BUPC and the baselines is statistically significant. Thus, improvements in GPU-load forecasting do not consistently translate into better cooling-power predictions.

\begin{table}[h]
\centering
\caption{Simulated cooling-plant power forecasting errors at 5- and 30-min horizons using the oracle plant model. Best values in bold.}

\label{tab:cool}
\footnotesize
\setlength{\tabcolsep}{6pt}
\begin{tabular}{lcccccc}
\toprule
& \multicolumn{3}{c}{5\,min ahead} & \multicolumn{3}{c}{30\,min ahead} \\
\cmidrule(lr){2-4}\cmidrule(lr){5-7}
Method & MAE & MSE & MASE & MAE & MSE & MASE \\
\midrule
BUPC & \textbf{0.919} & 13.6 & \textbf{0.448} & 2.013 & 39.9 & 0.981 \\
LSTM & 1.087 & 15.7 & 0.530 & 2.111 & 39.7 & 1.029 \\
Zero-shot & 0.930 & 12.8 & 0.453 & 2.174 & 41.6 & 1.059 \\
PC-Total & 1.012 & 13.2 & 0.493 & \textbf{2.002} & \textbf{36.2} & \textbf{0.975} \\
Zero-shot-Total & \textbf{0.919} & \textbf{9.4} & \textbf{0.448} & 2.336 & 45.1 & 1.138 \\
Repeat-last & 1.507 & 21.4 & 0.734 & 3.716 & 60.7 & 1.810 \\
\bottomrule
\end{tabular}

\end{table}


Cooling MSE is strongly influenced by abrupt 50--100\,kW chiller-power steps in the simulated plant. Seventeen such transitions occur during the 30-day simulation despite a fixed chiller schedule, potentially reflecting controller transitions or numerical behavior. Forecasts containing these events contribute 29--40\% of cooling MSE. The learned cooling forecaster, which does not require plant-state access, has 50--72\% higher MAE than the oracle plant model. At 30\,min, BUPC achieves its lowest MASE (1.475), whereas at 5\,min, zero-shot slightly outperforms BUPC (0.754 versus 0.769); both perform worse than persistence (0.734). These findings indicate that cooling-model dynamics, in addition to GPU-load forecast accuracy, limit cooling-power predictability.

\subsection{Forecast Uncertainty and Reliability}

The per-GPU uncertainty indicator $u_i$, defined in Section~\ref{sec:method}, characterizes the spread of predicted power. In an offline-corrector validation experiment, nominal 90\% per-GPU intervals achieve 84\% and 80\% coverage at 5- and 30-min horizons, respectively. For aggregate GPU power, the root-sum-square and summed per-GPU widths represent different error-dependence assumptions rather than calibrated prediction intervals. Their empirical coverage is 54\%/43\% and approximately 99--100\%, respectively, highlighting the need for aggregate-level calibration.

\begin{table}[b]
\centering

\caption{Adaptive conformal prediction intervals for aggregate GPU power at 5- and 30-min horizons on test days. Interval width (Width) and score are in kW, with width as a percentage of mean GPU load in parentheses. Lowest widths and scores in bold.}

\label{tab:intervals}
\footnotesize
\setlength{\tabcolsep}{3pt}
\begin{tabular}{lcccccc}
\toprule
& \multicolumn{3}{c}{5\,min ahead} & \multicolumn{3}{c}{30\,min ahead} \\
\cmidrule(lr){2-4}\cmidrule(lr){5-7}
Method & Coverage & Width & Score & Coverage & Width & Score \\
\midrule
BUPC & 89.9\% & \textbf{1.45 (5.3)} & 2.97 & 90.0\% & \textbf{2.61 (9.6)} & 4.45 \\
LSTM & 89.9\% & 1.58 (5.8) & 3.02 & 90.0 & 2.65 (9.7) & \textbf{4.40} \\
Zero-shot & 89.9\% & \textbf{1.45 (5.3)} & \textbf{2.96} & 90.0\% & 2.81 (10.3) & 4.61 \\
Repeat-last & 89.5 & 1.68 (6.2) & 3.22 & 89.9 & 2.70 (9.9) & 4.66 \\
\bottomrule
\end{tabular}
\end{table}

Adaptive conformal inference~\cite{gibbs2021aci} constructs 90\% aggregate prediction intervals using delayed forecast errors. Table~\ref{tab:intervals} reports empirical coverage (Cov.), mean interval width (Width), and interval score (Score), which penalizes both width and coverage violations. BUPC achieves 89.9\% and 90.0\% coverage at 5 and 30\,min, with mean widths of 1.45 and 2.61\,kW, corresponding to half-widths of approximately 2.7\% and 4.8\% of mean GPU load. Although BUPC yields the narrowest or tied-narrowest intervals, differences in interval score relative to other methods are not significant after Holm adjustment. Thus, the results support calibrated aggregate uncertainty estimation without establishing superiority over the baselines.

\begin{figure}[h!]
\centering
\includegraphics[width=\columnwidth]{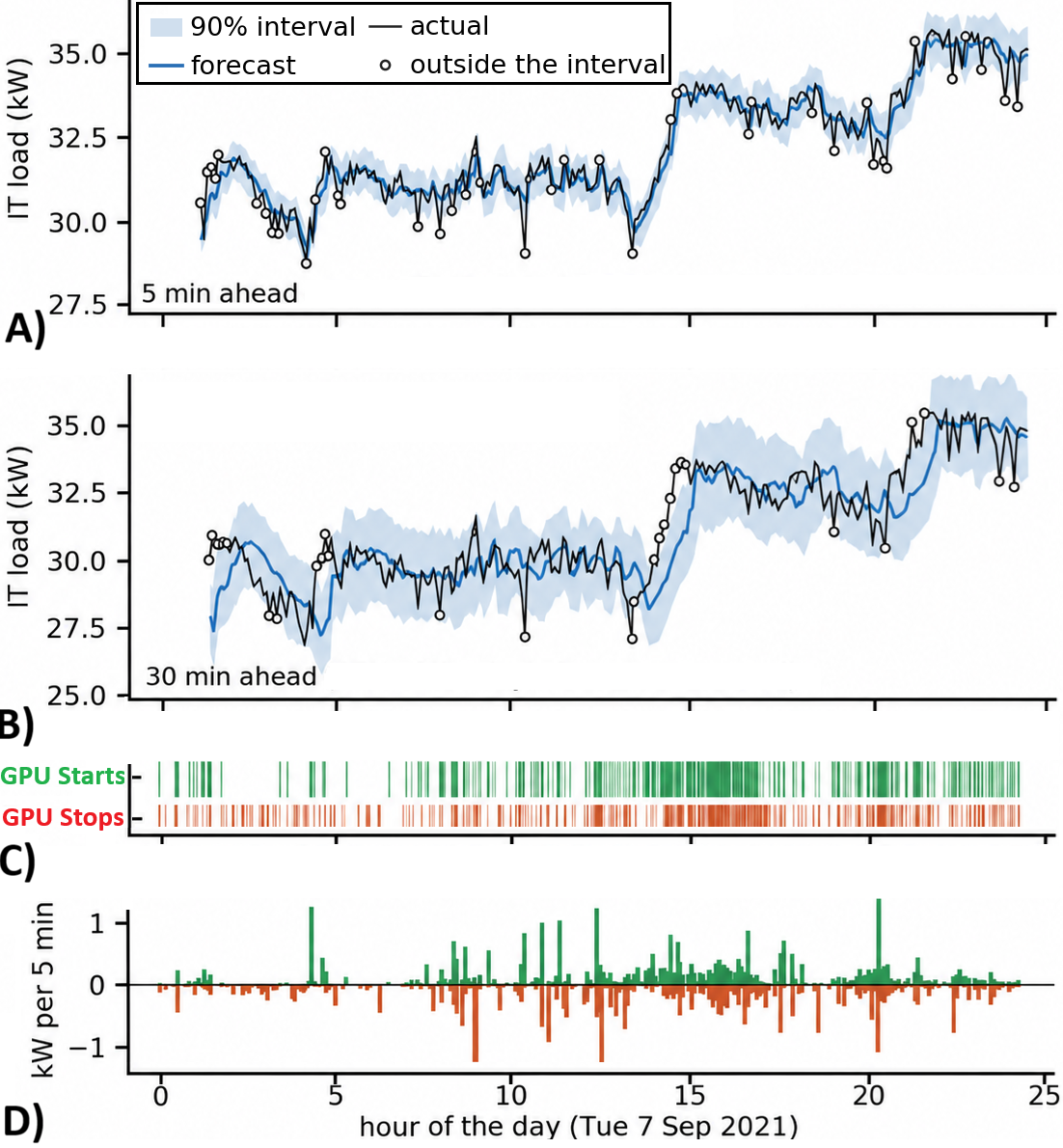}

\caption{Actual IT-load and BUPC forecasts of aggregate GPU power on Sept. 7, 2021: (A) 5-min forecasts and (B) 30-min forecasts with 90\% prediction intervals and marked coverage violations; (C) GPU job starts and stops; and (D) net power changes associated with job arrivals and departures.}

\label{fig:unc_day}
\end{figure}

Coverage deteriorates during poorly predicted operating events. Among forecast steps from forecasts overlapping synchronized GPU-power drops, coverage falls to 40\% and 64\% at 5 and 30\,min, respectively; at 30\,min, it reaches only 68\% during forecasts with the largest realized net job inflow. Fig.~\ref{fig:unc_day} illustrates clustered interval misses during a rising-load period. Scaling conformal intervals using the root-sum-square per-GPU uncertainty indicator improves the 5-min interval score by 5.1\% ($p=0.007$), while the improvement at 30\,min is not significant. These results show that near-nominal overall coverage can conceal poor reliability during abrupt power changes. 

\section{Conclusion}
\label{sec:conclusion}

This paper investigated bottom-up GPU-power forecasting using multichannel telemetry and an adaptive quantile predictor--corrector. Experiments on MIT Supercloud data demonstrated improved forecasting accuracy over an LSTM baseline at 5- and 30-min horizons, with the clearest advantage over zero-shot forecasting at 30\,min. However, bottom-up forecasting was not consistently superior to direct aggregate prediction. The corrector provided modest improvements in point accuracy but greater benefits for probabilistic forecasting. Analysis identified synchronized GPU-power drops and unanticipated job transitions as major sources of forecasting error. Although aggregate conformal intervals achieved approximately 90\% overall coverage, reliability deteriorated during abrupt power changes. Cooling simulations further showed that improved GPU-load forecasts do not necessarily yield more accurate cooling-power predictions. Future work will investigate workload-aware forecasting, event-sensitive uncertainty calibration, and validation using measured cooling-system data.

\section*{Acknowledgment}
This work was supported by the SUNY--IBM AI Research Alliance award.

\bibliographystyle{IEEEtran}
\bibliography{refs}

\end{document}